\documentclass[11pt,a4paper]{article}
\usepackage[T1]{fontenc}
\usepackage[utf8]{inputenc}
\usepackage{lmodern}
\usepackage[margin=25mm]{geometry}
\usepackage{graphicx}
\usepackage{amsmath,amssymb}
\usepackage{booktabs}
\usepackage{url}
\usepackage{xcolor}
\usepackage{tikz}
\usetikzlibrary{positioning,fit,backgrounds}
\usepackage[section]{placeins}
\usepackage[hidelinks]{hyperref}

\newlength{\fringeh}

\title{Surface Position Estimation and Three-Dimensional Shape Reconstruction from Interference Fringe Images Using Deep Learning}
\author{Yoshiki Kuronuma \and Tatsutoshi Shioda \and Kohei Watabe\\[1ex]
\normalsize Saitama University, 255 Shimo-Okubo, Sakura-ku, Saitama-shi, Saitama, 338-8570 Japan\\
\normalsize \{mkuro25, tshioda, kwatabe\}@mail.saitama-u.ac.jp}
\date{}

\begin{document}
\maketitle

\begin{abstract}
In-line inspection of industrial products requires non-contact, high-speed measurement of three-dimensional (3D) surface shape.
2D single-shot optical tomography acquires an interference fringe image of a cross section in a single exposure without mechanical scanning; however, noise and reduced fringe contrast make fringe detection unstable and cause defects in the reconstructed 3D shape.
This study formulates fringe detection as semantic segmentation of fringe regions using U-Net++ and compares it with a rule-based method that also provides pseudo labels for training.
Evaluation on coin images shows that the two methods are complementary: U-Net++ achieves a smaller RMSE of height error, while the rule-based method offers wider coverage.
\end{abstract}


\medskip
\noindent\fbox{\parbox{\dimexpr\linewidth-2\fboxsep-2\fboxrule}{\small
This is an English translation, prepared by the authors, of the following paper written in Japanese:
Y. Kuronuma, T. Shioda, and K. Watabe, ``Surface Position Estimation and Three-Dimensional Shape Reconstruction from Interference Fringe Images Using Deep Learning,'' ITE Technical Report, vol.~50, no.~24, ME2026-75, pp.~7--12, September 2026.
Copyright \copyright\ 2026 by The Institute of Image Information and Television Engineers (ITE).
Posted with the permission of ITE.
The content follows the original; notes added in translation are marked as ``Translator's note.''}}

\section{Introduction}

In recent years, as exemplified by the inspection of 3D semiconductor packaging, demand has grown in manufacturing for techniques that measure the 3D shape of objects quickly and accurately without contact~\cite{aryan2018,su2024}.
Contact-type shape measurement takes time and may damage the object; in full (100\%) inspection, where the measurement time per object directly determines production throughput, non-contact and high-speed measurement is indispensable.

Conventional non-contact measurement methods that require mechanical scanning are difficult to apply to high-speed full inspection and to manufacturing environments with vibration.
Optical coherence tomography (OCT) and white-light interferometry are well known as representative non-contact measurement methods with depth resolution on the order of a few micrometers~\cite{tomlins2005,degroot1995}.
Conventional methods such as time-domain OCT and vertical scanning white-light interferometry mechanically scan the reference optical path or the object position to obtain information in the depth direction.
Mechanical scanning limits the measurement speed, and in a vibrating environment, disturbances during scanning may appear as measurement errors.

In contrast, 2D single-shot optical tomography is a measurement method that acquires an interference fringe image of a cross section of the object in a single exposure without mechanical scanning~\cite{thai2023,dinh2022}.
Here, interference fringes are the bright and dark stripes produced by interference when light reflected from the object is superposed with reference light.
An interference fringe image (hereafter, fringe image) is a two-dimensional image in which such fringes are captured.
In a fringe image, one axis corresponds to the depth direction of the object and the other axis corresponds to the position within the cross section, and fringes appear at positions corresponding to the height of the object surface.
In other words, the curve traced by the fringes directly reproduces the surface relief in the cross section, and the fringe image can be read directly as a tomographic image of the object.
Therefore, the 3D shape can be reconstructed by detecting the fringe positions in the acquired fringe images to estimate the position of the object surface and by stacking the cross sections.
In addition, because a cross section is acquired in a single exposure without scanning, 2D single-shot optical tomography is suitable for measurement in vibrating environments.
The mechanism that eliminates mechanical scanning is described in Section~\ref{sec:principle}.

Fringe images obtained in actual measurements contain imaging noise and broken or vanished fringes caused by reduced fringe contrast; as a result, fringe detection becomes unstable and defects (missing regions) appear in the reconstructed 3D shape.
Because full inspection presupposes stable shape reconstruction without missing regions, fringe detection must be stable even for diverse objects and degraded surfaces.

In this study, we construct two fringe detection methods for fringe images, one based on rule-based pattern detection (hereafter, rule-based fringe detection) and one based on deep learning, and compare the effectiveness and continuity of fringe detection of the two methods.
For the deep learning method, we adopt U-Net++, which is widely used for semantic segmentation.

\section{Related Work}

Rule-based pattern detection methods, typified by thresholding, edge detection, and the Hough transform, have been widely used to detect specific patterns such as fringes and contours in images~\cite{otsu1979,canny1986,duda1972}.
A rule-based pattern detection method is a method that extracts pixels or shapes matching manually designed rules on brightness changes or shapes from an image.
Thresholding selects target pixels by their pixel values, edge detection extracts pixels where brightness changes abruptly, and the Hough transform detects shapes such as lines and circles by voting from a set of pixels.
However, in rule-based pattern detection, parameter tuning depends on the object and imaging conditions, and false and missed detections tend to occur under noise, reduced fringe contrast, and broken or curved fringes.

Phase-shifting and Fourier-transform methods are widely used as fringe analysis methods to obtain phase distributions from fringe patterns~\cite{bruning1974,takeda1982}.
The phase-shifting method is a high-accuracy method that computes the phase from multiple fringe images in which the relative phase between the reference and object beams is changed, and it requires multiple exposures.
The Fourier-transform method obtains the phase distribution by frequency analysis of a single fringe image containing a spatial carrier.

Vertical scanning white-light interferometry using the phase-shifting method is also adopted in commercial 3D profilometers and achieves high-accuracy surface shape measurement.
However, white-light interferometers require mechanical scanning in the depth direction, which leaves issues in measurement time and robustness to vibration.
Whereas the phase-shifting and Fourier-transform methods mainly aim to recover the phase distribution from fringes, this study addresses the problem of stably detecting the positions of the fringes corresponding to the object surface in images obtained by 2D single-shot optical tomography, and reconstructs the 3D shape without recovering the phase distribution.

Another approach to detecting specific patterns in images is semantic segmentation by deep learning.
Semantic segmentation is the process of classifying each pixel of an image into one of predefined classes, and it is widely used to extract target regions in measurement and inspection.
U-Net is a network that connects an encoder and a decoder with skip connections, enabling accurate region extraction even from a small amount of training data~\cite{ronneberger2015}.
U-Net++ is a network that aims to improve the segmentation accuracy of U-Net by introducing nested, dense skip pathways~\cite{zhou2018}.

Methods that extract fringe skeletons from fringe images using deep learning have also been proposed in recent years.
Li et al.\ proposed a method that automatically extracts fringe skeletons from noisy electronic speckle pattern interferometry (ESPI) images using U-Net~\cite{li2019}, and Liu et al.\ proposed a method that simultaneously extracts fringe skeletons and inpaints broken parts using a modified M-Net~\cite{liu2020}.
Whereas these studies aim to obtain fringe skeletons for phase analysis in ESPI, this study extracts, pixel by pixel, the fringe regions corresponding to the object surface from images obtained by 2D single-shot optical tomography and uses them for 3D shape reconstruction.
Furthermore, a feature of this study is that the detection results of rule-based fringe detection are used as pseudo labels to train the model.

\section{2D Single-Shot Optical Tomography and Challenges in Fringe Detection}
\label{sec:principle}

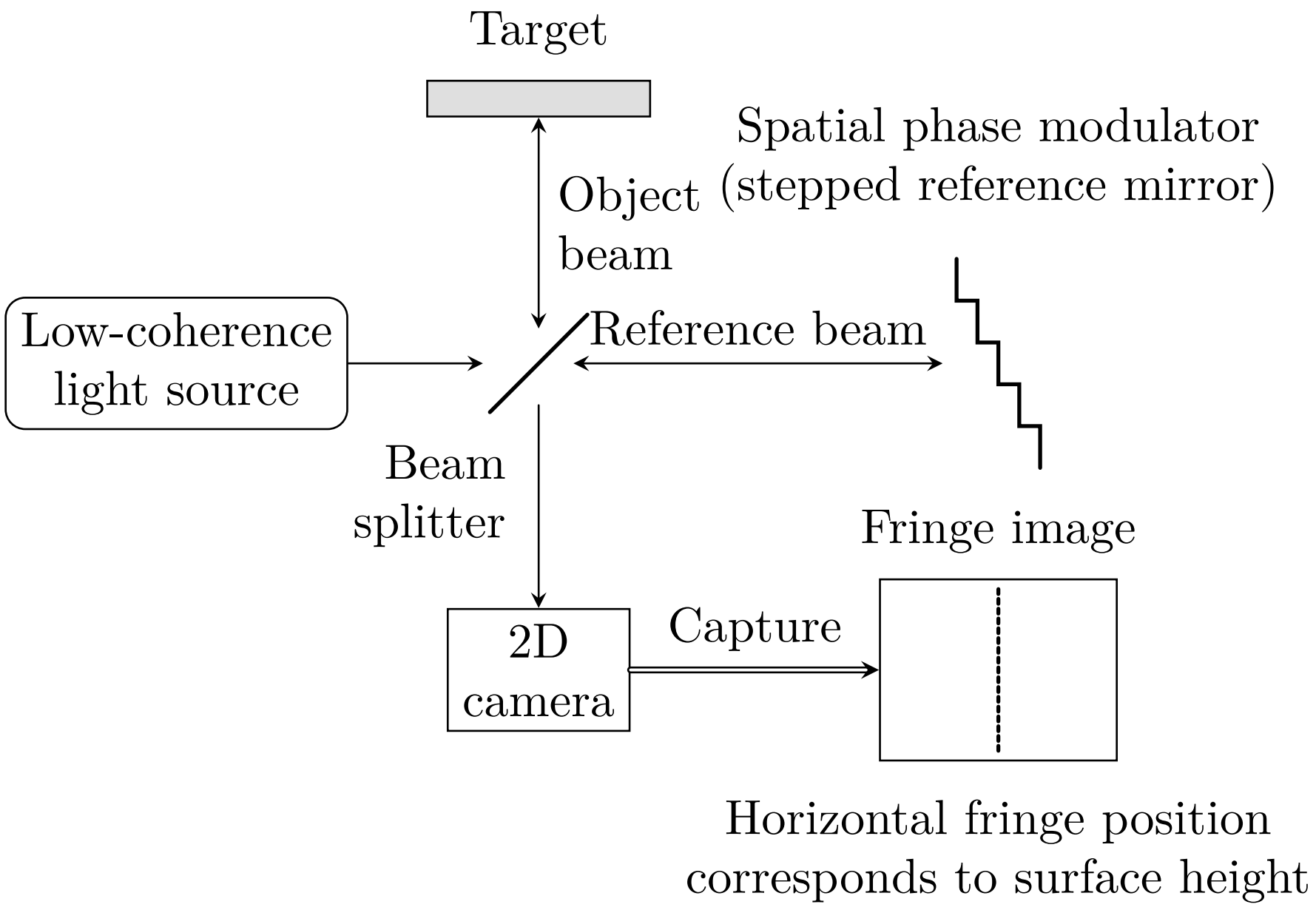
\begin{figure}[!htbp]
  \centering
  \resizebox{0.75\linewidth}{!}{\begin{tikzpicture}[font=\small, >=stealth, line cap=round]
  \node[draw, rounded corners, align=center, inner sep=3pt] (src) at (0,0) {Low-coherence\\light source};
  \coordinate (bs) at (2.6,0);
  \draw[thick] (2.25,-0.35) -- (2.95,0.35);
  \node[align=right, anchor=north east] at (2.5,-0.45) {Beam\\splitter};
  \node[draw, fill=gray!25, minimum width=16mm, minimum height=2.5mm] (obj) at (2.6,1.9) {};
  \node[above=0.5mm of obj] {Target};
  \draw[thick] (5.6,0.75) -- (5.6,0.45) -- (5.75,0.45) -- (5.75,0.15)
    -- (5.9,0.15) -- (5.9,-0.15) -- (6.05,-0.15) -- (6.05,-0.45)
    -- (6.2,-0.45) -- (6.2,-0.75);
  \node[align=center, anchor=south] at (5.9,0.95) {Spatial phase modulator\\(stepped reference mirror)};
  \node[draw, align=center, inner sep=3pt] (cam) at (2.6,-2.2) {2D\\camera};
  \node[draw, minimum width=17mm, minimum height=13mm] (img) at (5.9,-2.2) {};
  \draw[dash pattern=on 1pt off 1pt, thick] (5.9,-1.62) -- (5.9,-2.78);
  \node[above=0.5mm of img] {Fringe image};
  \draw[->] (src) -- (2.2,0);
  \draw[<->] (2.6,0.25) -- node[right, align=left] {Object\\beam} (obj);
  \draw[<->] (2.85,0) -- node[above] {Reference beam} (5.5,0);
  \draw[->] (2.6,-0.3) -- (cam);
  \draw[->, double] (cam) -- node[above] {Capture} (img);
  \node[align=center, anchor=north] at (5.9,-3.0)
    {Horizontal fringe position\\corresponds to surface height};
\end{tikzpicture}}
  \caption{Conceptual diagram of the configuration of 2D single-shot optical tomography.}
  \label{fig:optical_setup}
\end{figure}

In 2D single-shot optical tomography, height information of the object surface appears in the image as interference fringes through low-coherence interference.
Light from the source is split into an object beam and a reference beam; when the object beam reflected from the object surface is superposed with the reference beam, fringes appear in regions where the optical path difference between the two paths is small.
By using a spatial phase modulator to change the optical path length of the reference beam discretely according to the horizontal position in the image, the scan of the optical path length, which was conventionally performed by mechanical movement, is replaced by a change of position in the image.
With this configuration, which replaces the optical path length scan with the spatial direction, a fringe image of a cross section of the object is obtained in a single exposure without mechanical scanning.
Figure~\ref{fig:optical_setup} shows a conceptual diagram of the configuration of 2D single-shot optical tomography.

Multiple cross-sectional images are acquired while moving the object at a constant interval in the direction orthogonal to the cross section, and the fringe region corresponding to the object surface is extracted from each image.
The pixel coordinates of the extracted fringe region are converted to real-space coordinates within the cross section on the basis of the pixel size and the calibration values of the apparatus, and the acquisition position of each image is assigned as the coordinate in the direction orthogonal to the cross section.
By integrating these cross sections, a 3D point cloud representing the object surface is constructed.

\begin{figure}[!htbp]
  \centering
  \setlength{\fringeh}{0.36\linewidth}
  \begin{minipage}[b]{0.504\linewidth}\centering
    \includegraphics[height=\fringeh]{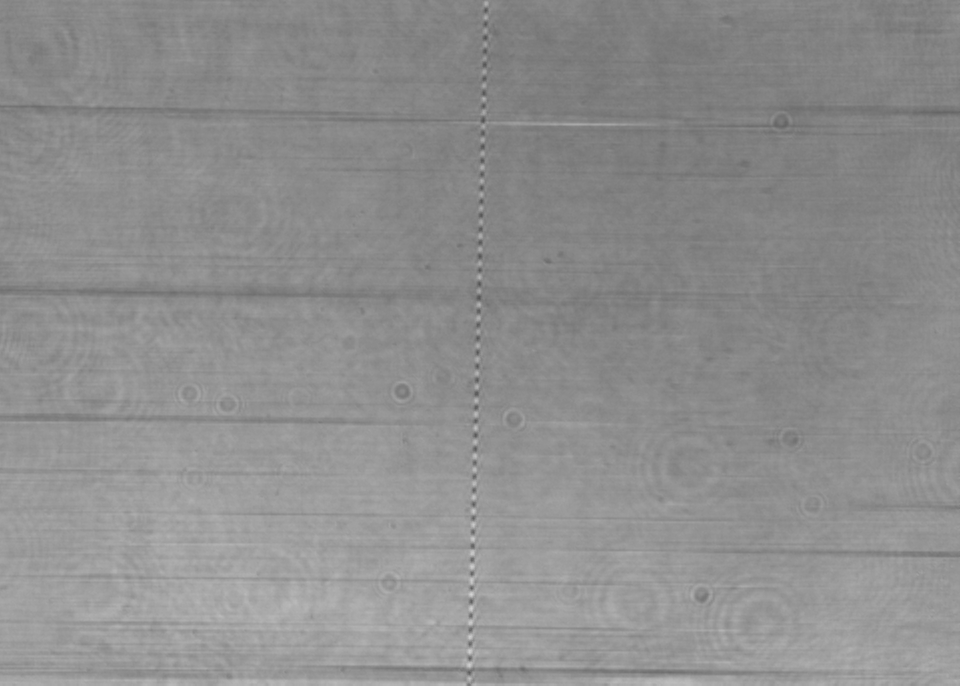}\\
    (a) Clear fringe image
  \end{minipage}\hfill
  \begin{minipage}[b]{0.445\linewidth}\centering
    \includegraphics[height=\fringeh]{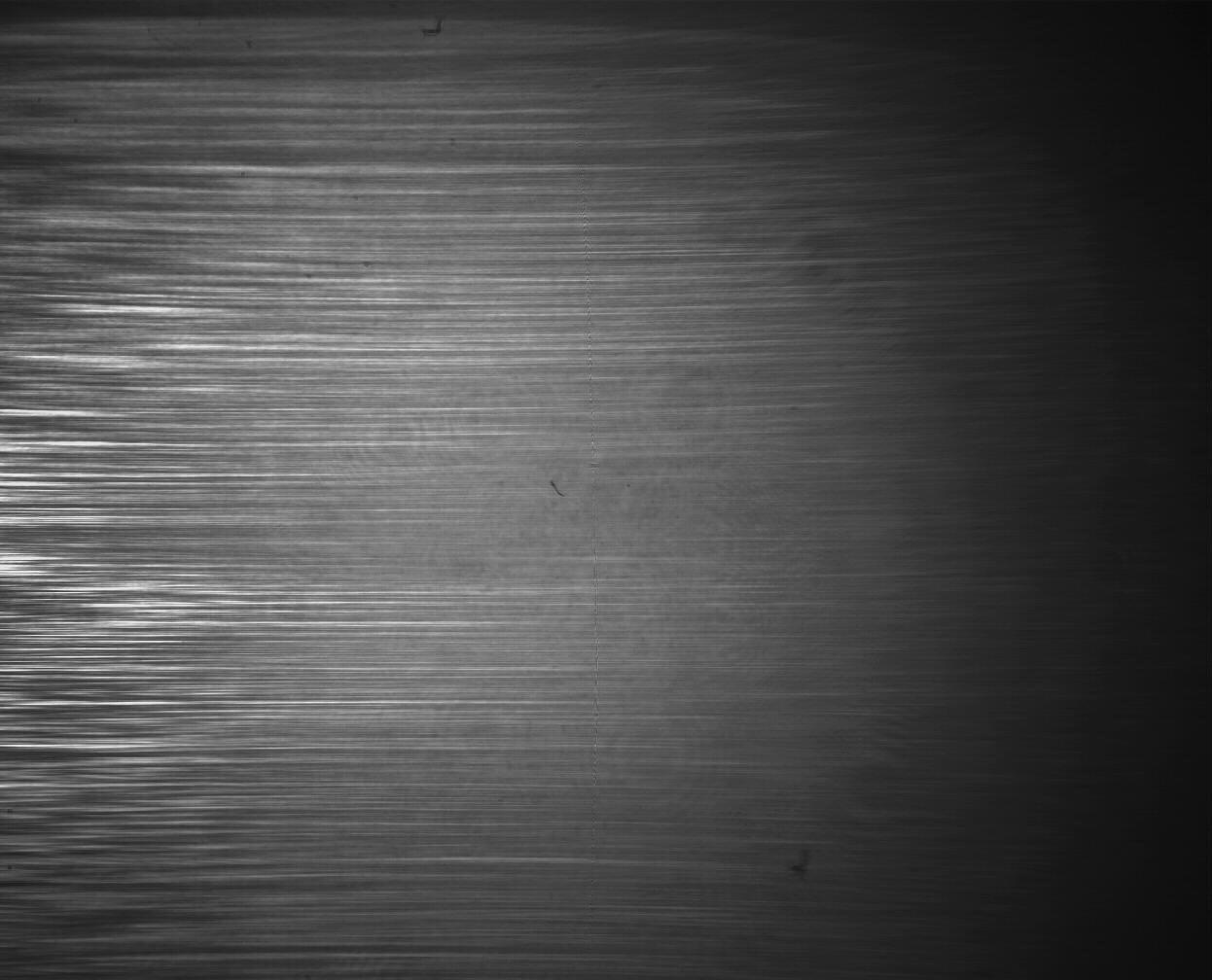}\\
    (b) Fringe image difficult to detect
  \end{minipage}
  \caption{Examples of fringe images. In (a), the vertical fringe at the center of the image appears clearly, whereas in (b) the fringe is buried in streak-like surface reflections and uneven brightness.}
  \label{fig:fringe_comparison}
\end{figure}

In actual measurement images, regions where the fringe region cannot be detected arise because of the surface condition of the object, reduced fringe contrast, and imaging noise.
The fringe contrast varies from region to region depending on the reflection characteristics of the object surface, and in regions with reduced contrast the fringe position becomes ambiguous.
Figure~\ref{fig:fringe_comparison} shows examples of a measurement image in which the fringe appears clearly and one in which the fringe is difficult to discern.

Failures in fringe detection appear as missing regions in the reconstructed shape, and the size and distribution of the missing regions determine the quality of the 3D shape.
Small isolated missing regions may be interpolated, but missing regions extending over wide areas make it difficult to reconstruct the surface shape.

\section{Fringe Detection Methods}

This section describes the fringe detection methods and the method of reconstructing the 3D shape from the detection results.
Specific parameter values of the methods and the data used to train the model are described in Section~\ref{sec:experiment}.

\subsection{Rule-Based Fringe Detection}
\label{sec:rule}

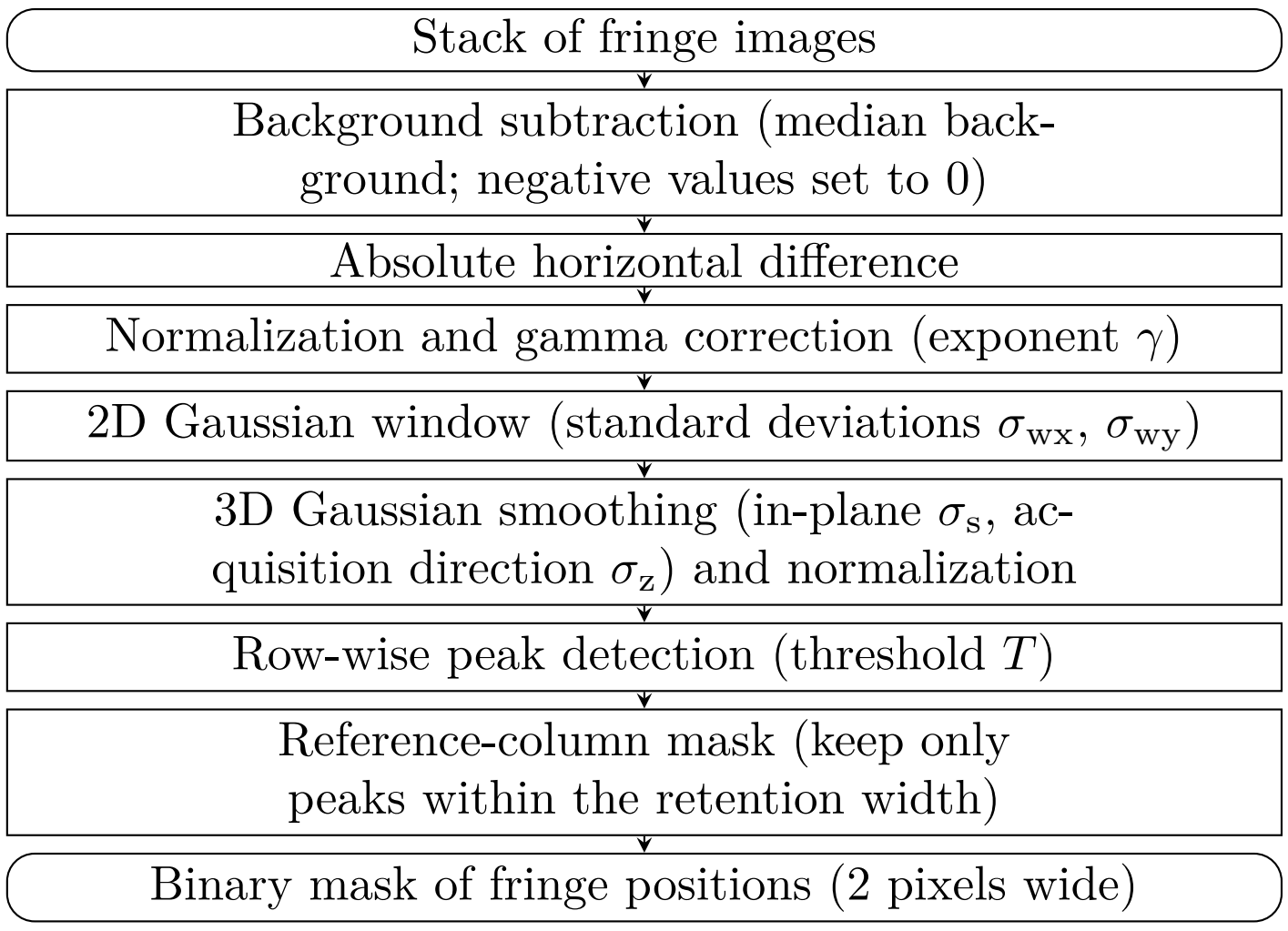
\begin{figure}[!htbp]
  \centering
  \begin{minipage}{0.6\linewidth}
    \begin{tikzpicture}[
  node distance=1.2mm,
  every node/.style={font=\small},
  io/.style={draw, rounded corners=2mm, text width=0.95\linewidth, align=center, inner sep=2pt},
  proc/.style={draw, text width=0.95\linewidth, align=center, inner sep=2pt},
  arr/.style={->, >=stealth}
]
\node[io]   (in)    {Stack of fringe images};
\node[proc, below=of in]    (bg)    {Background subtraction (median background; negative values set to 0)};
\node[proc, below=of bg]    (diff)  {Absolute horizontal difference};
\node[proc, below=of diff]  (gamma) {Normalization and gamma correction (exponent $\gamma$)};
\node[proc, below=of gamma] (win)   {2D Gaussian window (standard deviations $\sigma_{\mathrm{wx}}$, $\sigma_{\mathrm{wy}}$)};
\node[proc, below=of win]   (blur)  {3D Gaussian smoothing (in-plane $\sigma_{\mathrm{s}}$, acquisition direction $\sigma_{\mathrm{z}}$) and normalization};
\node[proc, below=of blur]  (peak)  {Row-wise peak detection (threshold $T$)};
\node[proc, below=of peak]  (mask)  {Reference-column mask (keep only peaks within the retention width)};
\node[io,   below=of mask]  (out)   {Binary mask of fringe positions (2 pixels wide)};
\draw[arr] (in) -- (bg);
\draw[arr] (bg) -- (diff);
\draw[arr] (diff) -- (gamma);
\draw[arr] (gamma) -- (win);
\draw[arr] (win) -- (blur);
\draw[arr] (blur) -- (peak);
\draw[arr] (peak) -- (mask);
\draw[arr] (mask) -- (out);
\end{tikzpicture}
  \end{minipage}
  \caption{Processing flow of rule-based fringe detection.}
  \label{fig:rulebased_flow}
\end{figure}

Rule-based fringe detection extracts the peak positions of the fringes by sequentially applying background subtraction, horizontal differencing, gamma correction, a Gaussian window, 3D Gaussian smoothing, row-wise peak detection, and a reference-column mask.
Figure~\ref{fig:rulebased_flow} shows the processing flow.

First, the median at each pixel position over the image stack is computed to estimate a background image.
The background image is subtracted from each image, and pixels with negative differences are set to 0, which suppresses fixed background components caused by uneven illumination and the optical system.

Next, the absolute difference between horizontally adjacent pixels is computed to enhance local brightness changes corresponding to the boundaries of the fringes.
The resulting difference images are normalized by the maximum value over the entire image stack, and gamma correction with exponent $\gamma$ is then applied to enhance weak responses.

Subsequently, a 2D Gaussian window is applied to emphasize responses near the center of the image.
The window is centered at the image center, and its standard deviations in the horizontal and vertical directions are $\sigma_{\mathrm{wx}}$ and $\sigma_{\mathrm{wy}}$, respectively.
Furthermore, 3D Gaussian smoothing with standard deviation $\sigma_{\mathrm{z}}$ in the acquisition direction of the image stack and $\sigma_{\mathrm{s}}$ in the in-plane horizontal and vertical directions is applied to suppress local noise, also using information from adjacent cross-sectional images.
The smoothed images are normalized so that the maximum value of each image is 255.

Then, in each row, the pixel with the maximum response is detected as the peak position of the fringe.
If the maximum response of a row is below a threshold $T$, the row is regarded as invalid.
Finally, a reference-column mask is applied to the detected peaks: the column with the largest number of detected peaks is taken as the reference column, and only peaks within a fixed retention width horizontally from the reference column are kept.
Because the target fringe appears continuously at limited horizontal positions in the image, false detections that occur far from the reference column can be removed.
The peak positions after the reference-column mask are extended by one pixel to the left and output as a 2-pixel-wide binary mask.
The gamma exponent $\gamma$, the standard deviations $\sigma_{\mathrm{wx}}$ and $\sigma_{\mathrm{wy}}$ of the Gaussian window, the smoothing standard deviations $\sigma_{\mathrm{s}}$ and $\sigma_{\mathrm{z}}$, the peak detection threshold $T$, and the retention width of the reference-column mask are parameters adjusted according to the object and imaging conditions; the values used in this experiment are given in Section~\ref{sec:experiment}.

In addition to the dependence on parameter tuning and the vulnerability to noise described in the related work, rule-based fringe detection has limitations inherent in its detection scheme, which selects only one point with the maximum response in each row.
False detections occur when noise stronger than the fringe exists in a row, fringes cannot be detected in rows with low fringe contrast, and multiple fringes cannot be detected simultaneously.

\subsection{Fringe Detection by Deep Learning (U-Net++)}

In this study, fringe detection is formulated as a semantic segmentation problem of fringe regions, and the fringe region is estimated by U-Net++.
The input is a single fringe image, and the output is a binary mask indicating whether each pixel belongs to the fringe region.

As the training targets (binary masks of the fringe region), the detection results of the rule-based fringe detection described in the previous subsection are used as pseudo labels.
Here, pseudo labels refer to labels for which the output of existing image processing, rather than manual annotation, is used as the training target.

In the pseudo labels, pixels corresponding to the fringe positions in the 2-pixel-wide binary mask output by rule-based fringe detection are treated as foreground and all other pixels as background, and each label is paired with the corresponding fringe image to form the training data.
For objects whose surfaces have fine relief, manually annotating fringe positions in a large number of images is impractical; therefore, the output of rule-based fringe detection is used as the training target, and labels for many images are created semi-automatically.

Although the pseudo labels may contain false and missed detections in each image, U-Net++ may reduce the influence of label errors that occur incidentally in individual images by learning the shape characteristics of fringes common to many training images.
In this study, we compare the two methods on images not used for training, including whether U-Net++ trained with pseudo labels can achieve fringe detection that surpasses its teacher, rule-based fringe detection.

\begin{figure}[!htbp]
  \centering
  \resizebox{0.9\linewidth}{!}{\begin{tikzpicture}[
  node distance=1.8mm and 4mm,
  every node/.style={font=\small},
  io/.style={draw, rounded corners=2mm, text width=0.36\linewidth, align=center, inner sep=3pt},
  proc/.style={draw, text width=0.36\linewidth, align=center, inner sep=3pt},
  phase/.style={draw, dashed, inner sep=3mm, rounded corners=1mm},
  arr/.style={->, >=stealth}
]
\node[io]   (timg)  {Training fringe images};
\node[proc, right=of timg] (rule) {Rule-based image processing};
\node[proc, below=of rule] (plabelnode) {Pseudo labels\\(2-pixel-wide binary masks)};
\node[proc, below=of timg] (pair) {Image--pseudo-label pairs};
\node[proc, below=of pair] (aug)  {Data augmentation\\(flips, brightness changes)};
\node[proc, below=of aug, text width=0.78\linewidth] (train)
  {Training of U-Net++ (encoder: ResNet50)\\(BCE loss + Dice loss, AdamW, early stopping)};
\draw[arr] (timg) -- (rule);
\draw[arr] (rule) -- (plabelnode);
\draw[arr] (plabelnode.west |- pair) -- (pair.east);
\draw[arr] (timg) -- (pair);
\draw[arr] (pair) -- (aug);
\draw[arr] (aug) -- (train);
\begin{scope}[on background layer]
  \node[phase, fit=(timg)(rule)(plabelnode)(pair)(aug)(train)] (trainbox) {};
\end{scope}
\node[font=\small\bfseries, fill=white, inner sep=1.5pt, anchor=west] at ([xshift=2mm]trainbox.north west) {Training};
\node[io,   below=6mm of train.south west, anchor=north west, text width=0.26\linewidth] (iimg) {Fringe image\\(single)};
\node[proc, right=of iimg, text width=0.24\linewidth] (model) {Trained\\U-Net++};
\node[io,   right=of model, text width=0.26\linewidth] (mask) {Binary mask of\\fringe region};
\draw[arr] (iimg) -- (model);
\draw[arr] (model) -- (mask);
\begin{scope}[on background layer]
  \draw[dashed, rounded corners=1mm] (trainbox.south west) |- ([yshift=-3mm]model.south) -| (trainbox.south east);
\end{scope}
\node[font=\small\bfseries, fill=white, inner sep=1.5pt, anchor=west] at ([xshift=2mm]trainbox.south west) {Inference};
\draw[arr, dashed] (trainbox.south -| model.north) -- (model.north);
\end{tikzpicture}}
  \caption{Flow of training and inference of U-Net++ fringe detection using pseudo labels.}
  \label{fig:unetpp_pipeline}
\end{figure}
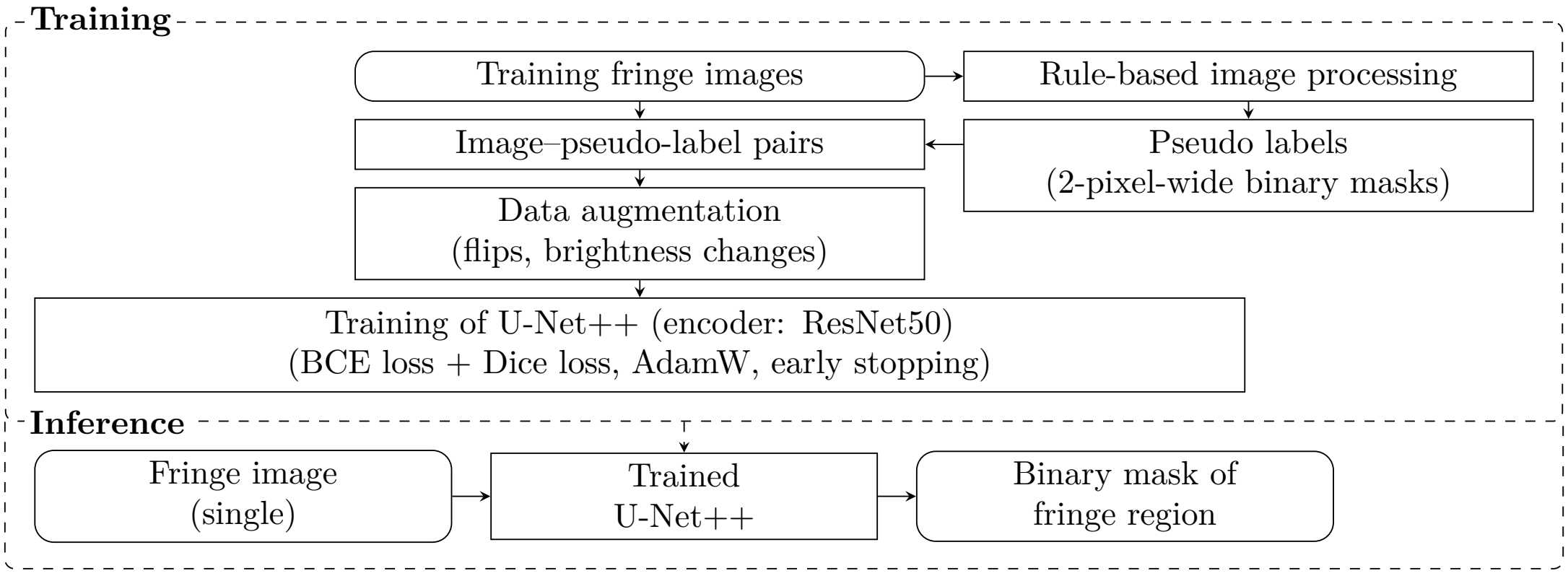

As the network, we adopt U-Net++~\cite{zhou2018} with ResNet50~\cite{he2016} as the encoder, trained with a weighted sum of the binary cross-entropy loss and the Dice loss~\cite{milletari2016} as the loss function.
AdamW~\cite{loshchilov2019} is used for optimization, and early stopping is applied to terminate training when the validation loss does not improve for a certain period.
Figure~\ref{fig:unetpp_pipeline} shows the flow from pseudo-label generation to training and inference.

\subsection{Surface Position Estimation and 3D Shape Reconstruction}

All pixels belonging to the fringe region estimated by U-Net++ are used as points corresponding to the position of the object surface.
Following the procedure described in Section~\ref{sec:principle}, the coordinates of each pixel are converted to real-space coordinates, and the fringe regions of the entire image stack are integrated to construct a 3D point cloud representing the object surface.

\section{Experiments and Evaluation}
\label{sec:experiment}

To compare the effectiveness and continuity of fringe detection and the accuracy of 3D shape reconstruction between rule-based fringe detection and U-Net++, we conducted fringe detection and 3D shape reconstruction experiments on measurement images of coins.
In the experiments, U-Net++ is trained on measurement images of coins, and both methods are applied to measurement images of a coin face not used for training.

The training data consist of 2,170 measurement images of coins (the young-tree side of a 1-yen coin and the numeral side of a 10-yen coin with a rusted surface) and the corresponding binary masks of the fringe region.
Table~\ref{tab:dataset} shows the breakdown of the dataset.

\begin{table}[!htbp]
  \centering
  \caption{Breakdown of the dataset.}
  \label{tab:dataset}
  \begin{tabular}{llr}
    \toprule
    Use & Coin face & Images \\
    \midrule
    Training/validation & 1-yen coin (young-tree side) & 2,000 \\
    Training/validation & 10-yen coin (numeral side) & 170 \\
    Evaluation & 1-yen coin (numeral side) & 200 \\
    \bottomrule
  \end{tabular}
\end{table}

Coins are adopted as training data because fine relief on their surfaces produces diverse fringes and objects of identical shape can be acquired stably and repeatedly.
Images were acquired while moving each object in the direction orthogonal to the cross section, with a movement interval of 10~$\mu$m for the 1-yen coin and 100~$\mu$m for the 10-yen coin.
The acquired images are grayscale images of $1246 \times 1008$ pixels.
In this experiment, the parameters of rule-based fringe detection were set as follows: gamma exponent $\gamma = 0.7$; Gaussian window standard deviations $\sigma_{\mathrm{wx}}$ of one-sixth of the image width and $\sigma_{\mathrm{wy}}$ of one-sixth of the image height; 3D Gaussian smoothing standard deviations of $\sigma_{\mathrm{s}} = 7$ pixels in-plane and $\sigma_{\mathrm{z}} = 1$ image interval in the acquisition direction; peak detection threshold $T = 10$; and a retention width of the reference-column mask of 45 pixels on each side of the reference column.
In contrast, in inference with U-Net++, each fringe image is used as an independent single input.

Twenty percent of the training images were randomly selected on a per-image basis as validation data, which were used for model selection and early stopping during training.
Because consecutively acquired images are similar to each other, the validation data are not used for the final performance evaluation.
For the final evaluation, fringe detection and 3D shape reconstruction were performed on 200 measurement images of the numeral side of a 1-yen coin that were used for neither training nor validation.

The main training conditions of U-Net++ are as follows.
The ResNet50 encoder was initialized with weights pretrained on ImageNet, the input images were resized to $1024 \times 1248$ pixels, and training was performed with an effective batch size of 4 (batch size 2 with gradient accumulation of 2).
The total number of parameters of the network is approximately 49.05 million.
The initial learning rate of AdamW was $10^{-3}$ and the weight decay was $10^{-4}$, and the binary cross-entropy loss and the Dice loss were added with equal weights.
The learning rate was multiplied by 0.5 when the validation loss stagnated for 5 epochs, and early stopping was applied when it did not improve for 15 epochs (up to 100 epochs).
Data augmentation consisted of horizontal flipping with probability 0.5, vertical flipping with probability 0.3, and brightness and contrast variation with probability 0.4 (range $\pm 0.2$); at inference, the output probability was binarized with a threshold of 0.5 to obtain the fringe region.
\textit{(Translator's note: The original paper omitted part of the data augmentation actually used in training. In addition to the above, the training also applied a random shift--scale--rotation (shift up to 5\%, scale up to 10\%, rotation up to $15^{\circ}$; probability 0.5) and Gaussian noise or Gaussian blur (probability 0.2). The results reported here were obtained with this full setting.)}

\begin{figure}[!htbp]
  \centering
  \includegraphics[width=0.6\linewidth]{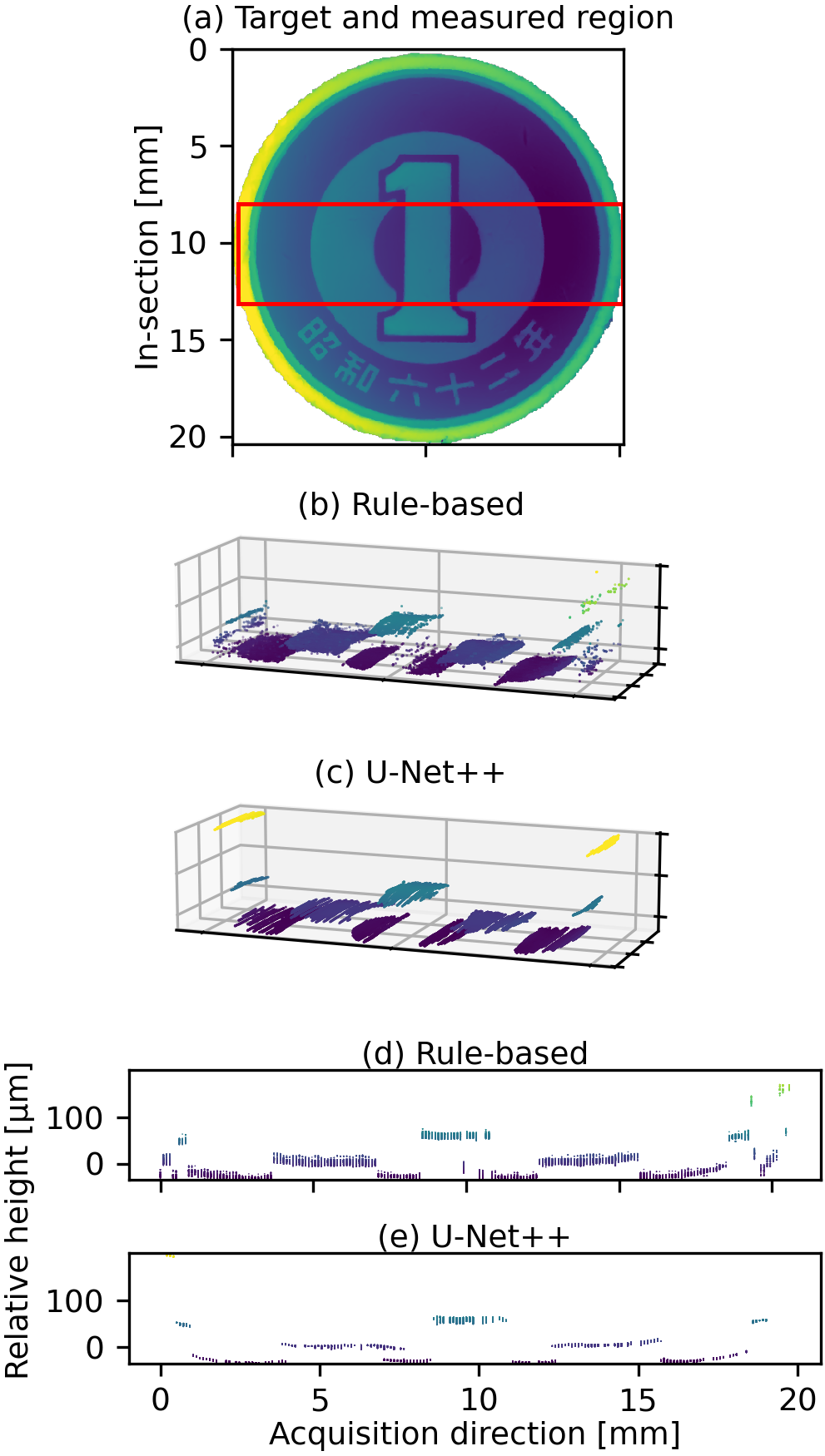}
  \caption{Measurement target and comparison of the reconstruction results of the two methods. (a) Display of the reference shape measured with the WI-5000 (target: numeral side of a 1-yen coin) and the measured region (red frame); (b) and (c) oblique views of the reconstructed 3D point clouds; (d) and (e) side views of the point clouds seen from the in-section direction.}
  \label{fig:results}
\end{figure}

As the reference for evaluation, we used the surface shape (Fig.~\ref{fig:results}(a)) acquired with an existing 3D profilometer based on vertical scanning white-light interferometry (KEYENCE WI-5000); the height error between the reference and reconstructed shapes and the valid rate of fringe detection were used as evaluation metrics.

To evaluate the spatial extent of missing regions, the maximum interval over which the surface position could not be estimated consecutively, in the in-section direction and in the acquisition direction of the image stack, was converted into physical length ($\mu$m) and defined as the maximum continuous missing width.
The height error was computed as the difference in height between the reference and reconstructed shapes at the same pixel after registering the two, and was summarized by the RMSE (overall error including outliers), the median absolute error (error at a typical pixel), and the 95th percentile (magnitude of large errors).
The valid rate is defined as the proportion of measurement positions at which reconstructed points were obtained among all measurement positions in the evaluation region.
Because the valid rate does not consider the correctness of the height of the reconstructed points, outliers caused by false detections are also counted as valid measurement positions.

In evaluating the accuracy of 3D shape reconstruction, a common geometric transformation was applied to both methods, taking advantage of the fact that their reconstruction results are generated from the same measurement grid, so that no difference in registration arises between the methods.
The height error was summarized in two ways: a full-region evaluation over all pixels at which each method output reconstructed points, and a common-pixel evaluation over the same 21,541 pixels at which both methods obtained reconstructed points.

Table~\ref{tab:height_error} shows the height errors of the two methods.
In the full-region evaluation, the RMSE was 18.3~$\mu$m for U-Net++ and 23.9~$\mu$m for rule-based fringe detection, which is smaller for U-Net++, whereas the median absolute error (9.9~$\mu$m and 7.7~$\mu$m) and the 95th percentile (49.0~$\mu$m and 34.2~$\mu$m) were smaller for rule-based fringe detection.
In the common-pixel evaluation, the RMSE was 13.7~$\mu$m for U-Net++ and 21.8~$\mu$m for rule-based fringe detection; the RMSE of rule-based fringe detection was 1.59 times that of U-Net++.

From these results, U-Net++ is superior in RMSE, which represents the overall error including outliers, whereas rule-based fringe detection has smaller errors at typical pixels and a wider reconstruction range; therefore, in the following, we also evaluate the reconstructable range and the proportion of the region reconstructed within a tolerance.

\begin{table}[!htbp]
  \centering
  \caption{Comparison of height errors (unit: $\mu$m; Median = median absolute error; p95 = 95th percentile). The full-region evaluation covers 29,443 pixels for U-Net++ and 34,101 pixels for rule-based fringe detection; the common-pixel evaluation covers the 21,541 pixels common to both methods. Bold indicates the better value.}
  \label{tab:height_error}
  \begin{tabular}{lrrrrrr}
    \toprule
    & \multicolumn{3}{c}{Full-region} & \multicolumn{3}{c}{Common-pixel} \\
    \cmidrule(lr){2-4}\cmidrule(lr){5-7}
    Method & RMSE & Median & p95 & RMSE & Median & p95 \\
    \midrule
    U-Net++ & \textbf{18.3} & 9.9 & 49.0 & \textbf{13.7} & 9.5 & \textbf{27.0} \\
    Rule-based & 23.9 & \textbf{7.7} & \textbf{34.2} & 21.8 & \textbf{7.5} & 29.7 \\
    \bottomrule
  \end{tabular}
\end{table}

\begin{table}[!htbp]
  \centering
  \caption{Comparison of the valid rate of fringe detection and the maximum continuous missing width (in-section direction and acquisition direction of the image stack). Bold indicates the better value.}
  \label{tab:coverage}
  \begin{tabular}{lrrr}
    \toprule
    & & \multicolumn{2}{c}{Max.\ continuous missing width ($\mu$m)} \\
    \cmidrule(lr){3-4}
    Method & Valid rate (\%) & In-section & Acquisition \\
    \midrule
    U-Net++ & 39.2 & \textbf{1,750} & \textbf{8,059} \\
    Rule-based & \textbf{45.6} & 4,078 & 16,428 \\
    \bottomrule
  \end{tabular}
\end{table}

The valid rate and the maximum continuous missing width were computed for each method to quantitatively compare the effectiveness and continuity of fringe detection (Table~\ref{tab:coverage}).
The valid rate of fringe detection was 45.6\% for rule-based fringe detection and 39.2\% for U-Net++; rule-based fringe detection output reconstructed points over a wider range.
The maximum continuous missing width in the in-section direction was 1,750~$\mu$m for U-Net++ versus 4,078~$\mu$m for rule-based fringe detection, and in the acquisition direction of the image stack it was 8,059~$\mu$m for U-Net++ versus 16,428~$\mu$m for rule-based fringe detection.
All of these values arise in columns at the image edges, where detections are sparse; in rule-based fringe detection, detection at the image edges is suppressed by the Gaussian window and the reference-column mask, and U-Net++ outputs no reconstructed points in regions it did not classify as fringes.

Figure~\ref{fig:results}(a) shows the numeral side of the 1-yen coin, which is the measurement target, and the measured region; Figs.~\ref{fig:results}(b) and (c) show oblique views of the 3D point clouds reconstructed by rule-based fringe detection and U-Net++, respectively; and Figs.~\ref{fig:results}(d) and (e) show side views of the point clouds seen from the in-section direction.
For both methods, the reconstructed points lie within a thin layer near the surface; rule-based fringe detection outputs reconstructed points over a wider range than U-Net++, and the heights of the reconstructed points increase at both ends of the measured region, which correspond to the rim of the coin.

\begin{figure}[!htbp]
  \centering
  \includegraphics[width=0.6\linewidth]{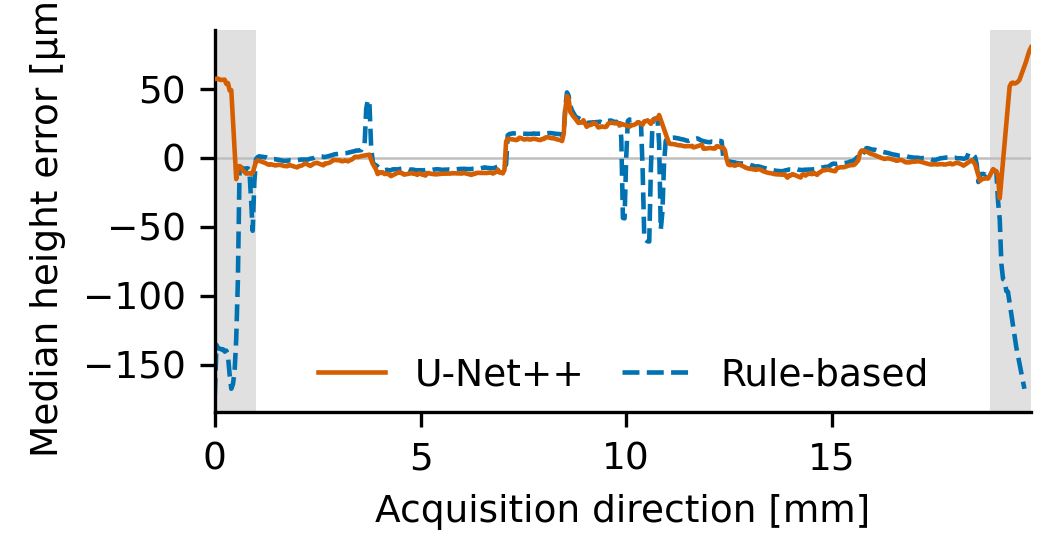}
  \caption{Median height error (reconstructed $-$ reference) at each position in the acquisition direction. The shaded bands are the 5\% intervals at both ends of the measured region and correspond to the rim of the coin.}
  \label{fig:error_profile}
\end{figure}

Pixels with large height errors are concentrated at both ends of the measured region, which correspond to the rim of the coin.
Figure~\ref{fig:error_profile} shows the median height error (the difference in height between the reconstructed and reference shapes) computed at each position in the acquisition direction.
Of the pixels for which the absolute error of U-Net++ exceeds 49~$\mu$m, 99.3\% lie within approximately 1~mm of either end; excluding both ends, the RMSE of U-Net++ becomes 12.6~$\mu$m and its 95th percentile 26.7~$\mu$m.
Because fringe contrast decreases at the rim, where the height changes greatly over a short distance, both methods show systematic errors in the rim region: U-Net++ deviates approximately 50~$\mu$m above the reference, and rule-based fringe detection deviates approximately 50 to 130~$\mu$m below it; fringe detection at the rim is therefore a challenge common to both methods.
Because Fig.~\ref{fig:error_profile} is computed for each position in the acquisition direction, errors at positions with few detected pixels appear with equal weight.
Rule-based fringe detection has few detected pixels at both ends of the measured region (4.2\% of its valid pixels, versus 7.4\% for U-Net++), so the large errors at the rim are hardly reflected in the median absolute error and the 95th percentile in Table~\ref{tab:height_error}.
In fact, the 99th percentile of the absolute error is 139.3~$\mu$m for rule-based fringe detection and 65.3~$\mu$m for U-Net++, so the rim errors are reflected in the 99th percentile.

As a metric integrating the reconstructable range and height accuracy, we computed the proportion of measurement positions in the measured region whose height was reconstructed within a tolerance (Table~\ref{tab:tolerance}).
With tolerances of $\pm$10, $\pm$20, and $\pm$30~$\mu$m, rule-based fringe detection achieved 41.9\%, 56.6\%, and 60.5\%, exceeding U-Net++ (28.3\%, 46.9\%, and 52.2\%) under all conditions.
Because rule-based fringe detection has small errors at typical pixels and also a wide reconstruction range, it was superior under all conditions in the integrated metric.
On the other hand, the increase when the tolerance was relaxed from $\pm$20 to $\pm$30~$\mu$m was only 3.9 and 5.3 percentage points.
Because positions with no reconstructed point are not counted even if the tolerance is relaxed, the upper limits of the proportion are 64.7\% for rule-based fringe detection and 55.8\% for U-Net++, and both methods level off as they approach these limits.

\begin{table}[!htbp]
  \centering
  \caption{Proportion of positions reconstructed within the tolerance (\%, over 52,732 pixels in the measured region). The upper limit is the proportion of positions at which reconstructed points were output; because it is computed on a 40~$\mu$m evaluation grid aligned with the reference shape, its denominator differs from that of the valid rate in Table~\ref{tab:coverage}. Bold indicates the better value.}
  \label{tab:tolerance}
  \begin{tabular}{lrrrr}
    \toprule
    & \multicolumn{3}{c}{Tolerance} & \\
    \cmidrule(lr){2-4}
    Method & $\pm$10~$\mu$m & $\pm$20~$\mu$m & $\pm$30~$\mu$m & Upper limit \\
    \midrule
    U-Net++ & 28.3 & 46.9 & 52.2 & 55.8 \\
    Rule-based & \textbf{41.9} & \textbf{56.6} & \textbf{60.5} & \textbf{64.7} \\
    \bottomrule
  \end{tabular}
\end{table}

\section{Conclusion}

In this paper, we constructed rule-based fringe detection and a U-Net++-based fringe detection method for fringe images obtained by 2D single-shot optical tomography, and compared the effectiveness and continuity of fringe detection and the accuracy of 3D shape reconstruction.
In experiments on the numeral side of a 1-yen coin, the RMSE of the height error was 18.3~$\mu$m for U-Net++ compared with 23.9~$\mu$m for rule-based fringe detection, confirming an improvement in 3D reconstruction accuracy in terms of the overall error including outliers.
On the other hand, rule-based fringe detection, which outputs reconstructed points over a wider range, was superior in the median absolute error, the reconstructable range, and the proportion of positions reconstructed within the tolerance, confirming that the two methods have complementary characteristics.

Future work includes expanding the reconstructable range of U-Net++, investigating training methods that enable it to surpass its teacher, and improving the accuracy of fringe detection in regions where the height changes abruptly, such as the rim.
We will also address interpolation of missing regions, application to diverse objects, expansion of the training data, and acceleration of processing.

\section*{Acknowledgments}

This work was supported in part by the JST University-originated New Industry Creation Fund, IJIE-GAP Fund Program (Grant Number: IJIE2025-23), and by JSPS KAKENHI Grant Numbers 25K01686 and 25K22226.

\end{document}